\documentclass{article}

\usepackage[T1]{fontenc}
\usepackage{microtype}
\usepackage{graphicx}
\usepackage{subfigure}
\usepackage{booktabs}
\usepackage{array}
\usepackage{amsmath}
\usepackage{amssymb}
\usepackage{xcolor}
\usepackage{placeins}
\usepackage{float}
\usepackage[hyphens]{url}
\usepackage{hyperref}

\usepackage{preprint}

\newcommand{\system}{MISO}

\newenvironment{packeditemize}{
\begin{list}{$\bullet$}{
\setlength{\itemsep}{1.5pt}
\setlength{\labelwidth}{8pt}
\setlength{\leftmargin}{10pt}
\setlength{\labelsep}{3pt}
\setlength{\listparindent}{\parindent}
\setlength{\parsep}{1.5pt}
\setlength{\parskip}{1.5pt}
\setlength{\topsep}{1.5pt}}}{\end{list}}

\begin{document}

\twocolumn[
\preprinttitle{Multi-Signal Internal-State Online Quality Monitoring for LLM Serving}

\begin{preprintauthors}
Yibo Zhao \quad Nengneng Yu \quad Sixian Xiong \quad Yunze Zhao \quad Zaoxing Liu
\preprintaffiliation{University of Maryland, College Park}
\end{preprintauthors}
\vskip 0.3in

\begin{abstract}
Internal-state probes can flag hallucinations, unsafe outputs, and prompt
injections while an LLM is still generating, at a fraction of the cost of text
judges. Production deployments need many such probes at once, chosen per
request and reading different layers and tokens. Yet serving engines replay
CUDA graphs over continuously batched requests, leaving no clean way to reach
activations: host hooks give up graph replay, in-graph probe kernels slow every
decoding step, and data-collection layers copy fixed layers whether or not any
monitor needs them. We present \system{} (\emph{Multi-Signal Internal-State
Online} monitoring), a system for LLM serving built on one idea: integrate
monitoring per \emph{observation}, one request's activation at one layer and
step, rather than per probe. Because
probe demand is sparse and overlapping, \system{} compiles all active monitors
into a per-step capture plan, captures each planned observation once inside an
unchanged CUDA graph, and shares it across monitors outside the graph. On vLLM,
\system{} adds at most 0.4\% median TPOT by default and 1.4--3.8\% under
16-monitor stress, versus 8.6--13.4\% for in-graph kernels that support only 9
of the 16 monitors. It exports $67\times$ fewer bytes than static capture and
powers a multi-agent guard that cuts hijacking propagation in AutoGen from 52\%
to 8\%.
\end{abstract}
]

\section{Introduction}
\label{sec:introduction}

Large language models (LLMs) now write code, answer high-stakes questions, and
act as agents that call tools on a user's behalf. Offline evaluation cannot
certify each of these requests: a well-benchmarked model can still
hallucinate~\cite{su2024mind,obeso2025realtime}, drift
mid-reasoning~\cite{yuan2026hiddenerror}, follow injected
instructions~\cite{ye2026roleconfusion}, or issue faulty tool
calls~\cite{yeats2026toolcalling}. Such failures surface during generation and,
in agentic pipelines, cascade into downstream steps. Serving systems therefore
need \emph{runtime quality monitoring} that catches correctness and safety
failures early enough to abort, resample, or gate a response.

Text-based monitors, such as post-hoc classifiers and LLM judges, dominate practice but have well-known limits: fluent text can hide factual
errors, most classifiers act only after generation ends, and judges run a
second model.
\emph{Internal-state probes} instead apply lightweight models to activations the
forward pass already
computes~\cite{azaria2023saplma,su2024mind,cunningham2025cheapmonitors},
exposing signals hidden from text before generation completes at little extra
cost. Probes are already deployed in production. Anthropic pairs them with external
classifiers to defend against jailbreaks at roughly $40\times$ lower
compute~\cite{cunningham2026constitutional}, and OpenAI and Google DeepMind use
them to flag harmful content~\cite{openai2026astra} and misuse in
Gemini~\cite{kramar2026gemini}.

Production model  monitoring, however, entails many probes at once. Different requests
call for different checks, and even one objective such as
hallucination or deception detection benefits from combining specialized
probes~\cite{luo2026pathways,natarajan2026targeted}. Outside proprietary
deployments, no system serves such a probe bank: probes are mostly evaluated
offline, and mainstream engines expose internal states only after a request
completes, only at the final layer, or only if declared at build
time~\cite{sglangissue,trtllm,vllmehs}.

\begin{figure}[t]
\centering
\includegraphics[width=0.75\columnwidth]{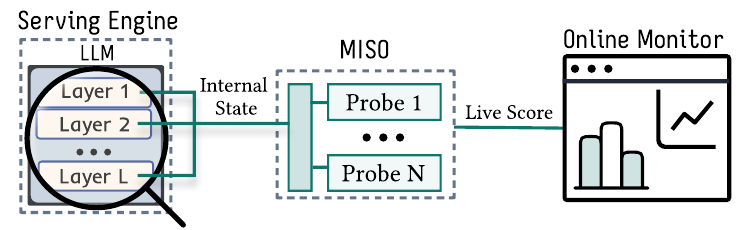}
\caption{\system{} exports selected internal states from a live serving
engine and scores them with concurrent probes during generation.}
\vspace{-3mm}
\label{fig:intro-overview}
\end{figure}

Ideally, each request would draw on an evolving bank of probes with three
properties: \emph{generality} across stateless and stateful probes of any size;
\emph{fine-grained control} over which probes run and which layers and tokens
they read, per request and per step; and \emph{performance}, delivering exact
scores in real time without slowing the requests being monitored. Production
engines make this hard. They replay each decoding step as a pre-recorded CUDA
graph over a continuously changing batch, so activations live only briefly
inside fixed kernels, with no host callback to read them. Existing approaches
each sacrifice one property. Eager
hooks~\cite{su2024mind,obeso2025realtime,shu2026streamingmoderation} are general
but forgo CUDA graphs and put probes on the critical path. Graph-compiled probe
kernels~\cite{wei2026runtimeobservability,blum2026xmix} keep graph speed but
suit only small per-token classifiers, and their cost grows with every probe
added. Data-collection layers such as DMI~\cite{yu2026dmi} and
MIA~\cite{fang2026mia} export activations asynchronously but have no notion of
monitors, so they copy a fixed set of layers every step, whatever active
requests need.

Our key insight is that the unit of integration should be the
\emph{observation}, one request's activation at one layer and step, rather than
the probe. Existing designs tie what to read to how to score: hooks and
compiled kernels read whatever each probe reads, and data-collection layers read
the same layers for every request. Separating the two lets the system exploit
two properties of monitoring demand. Demand is sparse, since active monitors
need only a small fraction of a step's observations (1.5\% of the bytes static
capture moves on our 50-declaration catalog), and it overlaps, since co-located
monitors often read the same observations.

We build \textbf{\system{}} (\emph{Multi-Signal Internal-State Online}
monitoring), a system for LLM serving built on this insight
(Figure~\ref{fig:intro-overview}). It plans capture
much as a database plans a scan. It compiles the declarations of all active \emph{monitors}
(deployed probes) into a per-step capture plan, captures each planned
observation once inside an unchanged CUDA graph, and hands it, outside the
graph, to every monitor that reads it. Per-step plans provide fine-grained
control, in-graph work grows with the observations a step needs rather than
with the number of probes, and probes of any complexity run off the critical
path.

Realizing this design raises three challenges. First, monitoring must not slow decoding, so graph kernels only copy planned rows into a bounded GPU ring, which DMI's data-collection transport~\cite{yu2026dmi} drains asynchronously. Second, the capture plan changes every step while the CUDA graph cannot change,
so \system{} toggles pre-installed capture nodes and rewrites per-HookPoint gather tables between replays instead of recapturing the graph. Third, heterogeneous monitors must share work, so a host executor delivers each
observation to all of its monitors, batches
per-request state updates, and merges compatible scoring across requests and
probes. Under overload, it scores eligible linear heads in-graph and drops best-effort monitors to protect critical ones.

We implement \system{} on vLLM and evaluate it on Llama-3.1-8B-Instruct and
Qwen3-32B-FP8 with a 16-monitor bank. \system{} reproduces offline scores of its captured states and adds at most 0.4\% median time per output
token (TPOT) under default monitoring and 1.4--3.8\% under 16-monitor stress,
whereas in-graph probe kernels (xMIx) add 8.6--13.4\% on Llama-8B while
scoring only 9 of the 16 monitors. Its capture plans cut exported bytes by
$67\times$, keeping export overhead within 2.1\% median TPOT versus up to 8.7\%
for DMI. A multi-agent safety guard built on \system{} catches 42.4--90.2\% of
prompt injections from unseen wrapper families, versus at most 25.7\% for text
detectors, and cuts hijacking propagation in AutoGen from 52\% to 8\%. We will
release our codebase as open source.

Our contributions are the observation abstraction and monitor interface
(\S\ref{sec:overview}), capture planning with reconfigurable in-graph capture
(\S\ref{sec:design}), and an evaluation with three baselines and a safety case
study (\S\ref{sec:evaluation}).

\section{Background and Motivation}
\label{sec:background}

\subsection{Internal-State Probes}

Internal-state probes map activations computed during an LLM forward pass to
monitoring signals, scoring intermediate tensors from selected layers and token
positions without altering generated tokens. Recent probes span both generation
quality and safety. On the quality side, probes detect
hallucinations~\cite{azaria2023saplma,su2024mind,obeso2025realtime}, assess
answer and code correctness~\cite{orgad2024llmsknow,dicicco2026codecorrectness},
estimate semantic uncertainty~\cite{kossen2024seps}, and flag chain-of-thought
errors~\cite{yuan2026hiddenerror}, faulty tool
calls~\cite{yeats2026toolcalling}, or failing agent
episodes~\cite{ruan2026doomed}. On the safety side, probes catch harmful
requests, jailbreaks, and policy-violating
outputs~\cite{cunningham2025cheapmonitors,kramar2026gemini,shu2026streamingmoderation},
predict prompt-injection success via role confusion~\cite{ye2026roleconfusion}, and flag
deception~\cite{goldowskydill2025deception,natarajan2026targeted}, reward
hacking~\cite{wilhelm2026rewardhacking}, and code
vulnerabilities~\cite{khatri2026prefill}.

The appeal of probes is threefold. First, internal activations expose signals
that output-level monitors cannot access, such as whether a model internally
represents the correct answer~\cite{orgad2024llmsknow} or whether a jailbreak has shifted its internal harmfulness representation~\cite{he2026jailbreakscope}.
Second, probes fire during prefill~\cite{cunningham2025cheapmonitors} or
decoding~\cite{su2024mind,obeso2025realtime} before completion,
enabling early aborting, resampling, steering, or gating. Finally, reusing
existing activations avoids extra model inference. An Anthropic study
contrasts about 25\% inference cost for an LLM safety filter with an
illustrative 0.1\% for a linear probe~\cite{cunningham2025cheapmonitors}.

\subsection{Multi-Signal Quality Monitoring}

A serving deployment must run different combinations of probes across
applications: an agent request may need tool-call checks and prompt-injection
monitoring, while a reasoning request may need hallucination probes over its
trace and harmful-output checks. Goodfire likewise recommends running
specialized probes for cybersecurity risks, chemical and biological threats,
and explicit content in parallel~\cite{goodfire2026probemonitors}. Even one
objective benefits from several specialists: \citet{luo2026pathways} combine
expert probes for question-dependent and answer-internal truthfulness signals,
and \citet{natarajan2026targeted} find that no single deception probe performs
best across scenarios. Because required signals vary, requests should select
which probes run, as vLLM Semantic Router Iris already does for plugins such as
jailbreak and hallucination detection~\cite{vllm2026iris}.

Co-located probes also differ in how they read and process activations. Simple
probes apply a stateless linear classifier to one layer at one position, such
as the end of prefill or the final token; others read many layers at every
decoding step, accumulate per-request state, and run multi-layer perceptrons or
small transformer encoders. Score delivery ranges from streaming alerts during
decoding to a single verdict at completion.

\subsection{Internal Observability under Optimized LLM Serving}

Production engines serve a changing batch at each decode step by replaying
pre-captured CUDA graphs over fixed buffers, so intermediate activations are
consumed within the forward pass and never exposed. Accessing them online requires either
inserting graph-safe kernels into the forward pass or exporting selected
activations outside the engine. Standard interfaces support export only in
restricted forms. vLLM's extraction path saves requested hidden states to
per-request files returned after completion~\cite{vllmehs}, SGLang releases expose only final-layer hidden states~\cite{sglangissue}, and TensorRT-LLM requires
marking output tensors before engine build~\cite{trtllm}.

\subsection{From Offline Probes to Production Monitoring}

Most probes in Section~2.1 are developed and evaluated offline as standalone
classifiers. Implementations that run online typically attach synchronous hooks
under eager
execution~\cite{su2024mind,obeso2025realtime,shu2026streamingmoderation}, which
gives up CUDA-graph replay and places probe computation on the inference
critical path. Export-only systems move scoring off the serving path.
DMI~\cite{yu2026dmi} captures installed HookPoints every step and filters only
whole requests, while the released MIA~\cite{fang2026mia} runs per-layer capture
kernels every step and drains all installed layers via a GPU aperture before
filtering layers at readback. Neither narrows capture
and transfer to active requests' layers and positions
(Section~\ref{sec:eval-selection}). Other systems
compile probes into graph-safe GPU kernels: one hard-codes a single fixed
monitor~\cite{wei2026runtimeobservability}, and xMIx compiles all applications
into the serving path and activates them at runtime~\cite{blum2026xmix}. This
suits small per-token linear classifiers, but heavier probes that invoke
auxiliary encoders~\cite{barshalom2025actvit} still run synchronously and delay
the serving batch, and probes that retain per-request state across
steps~\cite{chrabaszcz2026monologue} or combine layers~\cite{barshalom2025actvit}
must hold that state in GPU memory for every request and probe. Integrating
each probe as a separate kernel also repeats activation reads and scoring, so
overhead grows linearly with the number of active probes.

These designs share a common limitation. They treat the probe as the unit of
integration, so what the engine reads depends on which probes exist rather than
on what active requests need. Probe demand, however, is sparse, because each
request selects a few monitors that read a few layers at a few positions, and it
overlaps, because co-located probes often read the same residual-stream
states from middle and later layers. We call a request's activation at one layer
and step an \emph{observation}; Section~\ref{sec:overview} builds \system{}
around it.

\section{System Overview}
\label{sec:overview}

\subsection{Design Goals and Challenges}
\label{sec:challenges}

\system{} supports online multi-signal monitoring during optimized LLM serving
with \emph{generality} across stateless and stateful probes, \emph{fine-grained
control} over per-request and per-step selections, and \emph{performance} that
preserves CUDA-graph decoding. Realizing this design raises three
systems challenges.

\noindent\textbf{Challenge 1: Online monitoring with low inference overhead.}
CUDA-graph replay permits no per-layer host callbacks, so activations must be
captured by graph-safe operations before subsequent kernels overwrite their
buffers. Exporting these tensors or running stateful and heavy probes
synchronously on the forward path stalls decoding and degrades throughput and
token latency.

\noindent\textbf{Key idea.}
We decouple in-graph capture from out-of-graph probe execution: graph kernels
only copy selected rows into a bounded GPU ring that an asynchronous
transport~\cite{yu2026dmi} drains to the host, so transfer and scoring overlap
with later decoding steps.

\noindent\textbf{Challenge 2: Runtime-adaptive capture under fixed CUDA graphs.}
Requests in a continuous batch select different monitors and enter or finish at
every step, while monitors within a single request also trigger at different
positions such as prefill end, every decoded token, or completion. Capturing
every candidate tensor across the full batch wastes memory and bandwidth, yet
rebuilding CUDA graphs on demand negates graph replay.

\noindent\textbf{Key idea.}
We reconfigure pre-captured graph nodes and per-HookPoint gather tables at each
step, exporting only the active tensor kinds, layers, and request rows without
rebuilding CUDA graphs.

\noindent\textbf{Challenge 3: Multi-signal scaling across heterogeneous monitors.}
Executing monitors independently repeats tensor capture, host delivery, and
scoring as active probes grow. Sharing this work is complicated because
co-located monitors read partially overlapping layers and positions while
diverging between stateless per-token scoring and stateful cross-step
accumulation.

\noindent\textbf{Key idea.}
We use the observation as the unit of sharing, exporting the step-level union
of required states once and batching state updates and compatible scoring
operations across requests and monitors on the host.

\subsection{Monitoring Interface}
\label{sec:model}

To let the controller plan capture and the probe executor schedule scoring
without inspecting probe internals, \system{} represents each deployed probe as
a \emph{monitor} $p$ that pairs a scoring program $f_p$ with a four-field input
declaration and an optional delivery policy $\delta_p$,
\begin{equation}
  p = \bigl(f_p,\underbrace{\langle
  \text{kind},\text{layers},\text{steps},\text{consumes}
  \rangle}_{\text{declaration}},\delta_p\bigr).
  \label{eq:monitor}
\end{equation}
Outside the serving graph, $f_p$ consumes exported observations and emits
\emph{score events} tagged by request and token position.

\begin{figure}[t]
  \centering
  \includegraphics[width=0.84\linewidth]{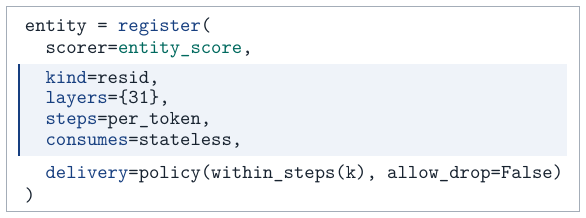}
  \caption{Registering an entity monitor: a declaration of what it reads plus a
delivery policy.}
  \label{fig:registration}
\end{figure}

\begin{figure*}[!t]
  \centering
  \includegraphics[width=\textwidth]{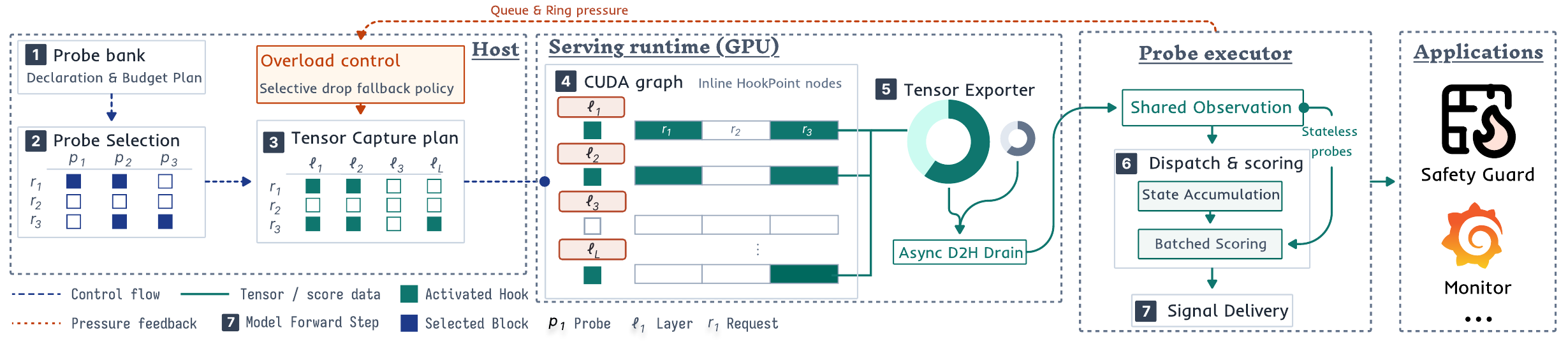}
  \vspace{-3mm}
  \caption{\system{} architecture. The controller compiles monitor declarations
and per-request selections into per-step capture plans; the exporter applies
them in-graph, and the host executor scores shared observations.}
  \label{fig:architecture}
\end{figure*}

\noindent\textbf{Monitor declaration and policy.}
Figure~\ref{fig:registration} registers an entity
monitor~\cite{obeso2025realtime}. Here \emph{kind} selects the tensor family,
such as residual-stream states (\texttt{resid}) or attention outputs, and
\emph{layers} selects model layers (\texttt{\{31\}}). \emph{Steps} specifies
capture positions such as every generated token (\texttt{per\_token}) or
completion boundaries, and \emph{consumes} distinguishes \emph{stateless}
per-observation scoring from \emph{stateful} cross-step accumulation (e.g.,
mean-pooling).

The optional policy $\delta_p$ (\texttt{delivery} in
Figure~\ref{fig:registration}) specifies score timeliness and overload behavior
(Section~\ref{sec:overload-control}). Offline logging monitors omit a latency
target, while streaming monitors set \texttt{within\_steps(k)} to bound how
many additional tokens a request may generate before the score arrives.
\texttt{allow\_drop} marks whether a best-effort monitor may be skipped under
sustained overload, while \texttt{allow\_drop=False} protects critical
monitors.

\subsection{Architecture Overview}
\label{sec:architecture}

Figure~\ref{fig:architecture} shows \system{}'s three runtime components.
Applications register monitors into a bank and attach per-request selections on
arrival. At each step, the \emph{monitoring controller}
(Section~\ref{sec:capture-planning}) compiles active selections into a
step-level capture plan and enforces delivery policies under overload. Guided
by this plan, the \emph{reconfigurable tensor exporter}
(Section~\ref{sec:data-pipeline}) enables only the planned capture points and
gathers only the selected request rows inside the CUDA graph, draining payloads
asynchronously to host memory. Outside the graph, the \emph{host probe
executor} (Section~\ref{sec:probe-execution}) dispatches shared observations to
monitors, batches state updates and scoring, and streams scores to
applications.

\section{System Design}
\label{sec:design}

\subsection{Reconfigurable Tensor Capture and Export}
\label{sec:data-pipeline}

\noindent\textbf{Asynchronous in-graph capture and export.}
To capture transient activations without breaking CUDA-graph replay or stalling
on host transfers, \system{} reuses the asynchronous staging transport of the open-source Deep Model
Inspector (DMI)~\cite{yu2026dmi} as its data-collection layer. Before graph capture, \system{}
inserts lightweight \emph{HookPoint} kernels into the CUDA graph after
candidate producers such as per-layer residual-stream or attention outputs.
During replay, each active HookPoint copies live activations via
device-to-device (D2D) transfers into a bounded GPU payload ring before later
kernels overwrite them. A paired host-mapped metadata ring records slot
descriptors and readiness flags so graph-replayed kernels and the host exporter
progress without per-layer Python callbacks. Because each descriptor records the
step's layer and request-row layout at capture time, the host maps ready slots
directly to requests and token positions without synchronization. A background
exporter polls ready entries, streams payloads to host memory via asynchronous
device-to-host (D2H) transfers, and reclaims slots as later steps run. DMI, however, provides only this collection path and has no notion of monitors.
\system{} adds per-step capture planning over multiple monitors
(Section~\ref{sec:capture-planning}), hook and row reconfiguration (below), and
shared host execution with overload control (Sections~\ref{sec:probe-execution}
and~\ref{sec:overload-control}).

\begin{figure}[t]
  \centering
  \subfigure[Capture and export cost.\label{fig:dmi-capture-profile}]{%
    \includegraphics[width=0.46\columnwidth]{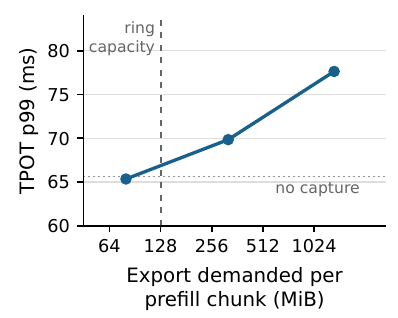}}
  \hfill
  \subfigure[Ring reservation cost.\label{fig:dmi-ring-profile}]{%
    \includegraphics[width=0.46\columnwidth]{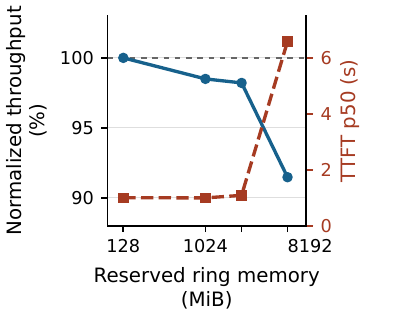}}
  \caption{Static capture cost on Qwen3-32B-FP8 with no probes: (a)~all
HookPoints into a 128~MiB ring; (b)~larger rings at 16~req/s, which take
KV-cache memory.}
  \label{fig:dmi-profiles}
\end{figure}

\noindent\textbf{Why data collection alone is insufficient.}
Static HookPoints capture every installed location, and uniform request-level
filters~\cite{yu2026dmi} apply one shared mask across all hooks without
per-hook toggling, positional gather, or multi-monitor compilation. On
Qwen3-32B-FP8, capturing all 65 residual-stream points across a 2,048-token
prefill chunk produces 1.3~GiB of bfloat16 payload, outpacing drain on a compact
ring and stalling inference or forcing fallback execution
(Figure~\ref{fig:dmi-capture-profile}). Enlarging the ring instead takes GPU
memory from the key-value (KV) cache (Figure~\ref{fig:dmi-ring-profile}), lowering concurrency or triggering
preemption~\cite{vllm2026optimization}. Guided by per-step plans
(Section~\ref{sec:capture-planning}), \system{} reconfigures hooks and rows
under fixed rings and graphs.

\noindent\textbf{Hook-dimension reconfigurability.}
Because HookPoints are pre-installed at all candidate locations before graph
capture, \system{} toggles each node across replays. Right after enqueuing a
HookPoint kernel during capture, the producer calls
\texttt{cudaStreamGetCaptureInfo} to record the node handle with its tensor kind
and layer, retaining the captured graph bound to its executable so handles stay
valid across replays. Before each decode-graph replay, unchanged executables run
untouched, and when the enabled set changes, the runtime waits for that
executable's prior replay event and updates only the changed nodes via
\texttt{cudaGraphNode\allowbreak SetEnabled}. Disabling a node skips its D2D
copy, ring reservation, and metadata entry. Pre-installing all 129 HookPoints on
a 32-layer model adds under 0.02~ms on the host per step and about 0.2~$\mu$s
per disabled GPU node.

\noindent\textbf{Request-dimension reconfigurability.}
Continuous batching mixes multi-row prefill chunks and single-row decode tokens
from requests with different monitor selections in the same activation tensor.
Rather than copying the full batch tensor at an active HookPoint, \system{}
maintains a per-HookPoint gather table of contiguous \texttt{(start, count)}
row ranges at a fixed device address. The HookPoint kernel reads this table to
copy and reserve ring space only for the selected rows, updating row selections
across steps without graph recapture. Across steps, the runtime uploads only
modified tables in a single asynchronous host-to-device (H2D) copy, and reuses
existing device tables directly during decode steps when requests keep their
batch slots. The same node-control and gather mechanism
also backs the optional in-graph projection nodes used under overload
(Section~\ref{sec:overload-control}).

\subsection{Capture Planning and Overload Control}
\label{sec:capture-planning}
\label{sec:overload-control}

\noindent\textbf{Compiling monitor declarations.}
The controller maps per-request monitor declarations onto scheduled prefill and
decode rows at each step $t$ via Equation~\eqref{eq:monitor}. Matching each
selected monitor's \emph{steps} field against scheduled positions, it takes the
union of required observations across active requests to form $D_t$, so shared
observations add host scoring without extra capture or export.

From $D_t$, the controller emits the enabled HookPoints, per-HookPoint merged
gather tables (Section~\ref{sec:data-pipeline}), and a consumer map for host
monitors (Section~\ref{sec:probe-execution}), updating plans incrementally. For
positions resolved after later tokens arrive, such as reasoning boundaries, the
plan captures candidates in a bounded lookback window
(Section~\ref{sec:probe-execution}).

\noindent\textbf{Overload control.}
When asynchronous export and host scoring keep pace with decoding, both overlap
with forward execution and run the full demand $D_t$. Overload arises at two
stages. Export overload occurs when $D_t$ exceeds free ring space or D2H drain
rate, such as under PCIe contention from KV-cache
offloading~\citep{gao2024cachedattention}, adapter loading~\citep{sheng2024slora},
or preemptive foreground scheduling~\citep{shen2025xsched}. Host compute overload
occurs when bursts, heavy completion monitors, or tokenization saturate the host
executor. Before each step, the controller checks free ring space, drain rate,
queue depth, and an offline profile against a budget model
(Appendix~\ref{sec:appendix-scheduler}) to locate overload and quantify excess
demand.

All-layer monitors add many unshared captures that spike export volume. Under
export overload, the controller replaces eligible raw rows with their linear-probe scores
before dropping work. Each HookPoint pre-captures an optional linear-projection node
with $K$ weight slots, kept disabled by default to avoid forward-path cost when
bandwidth suffices or host monitors need the raw row
(Section~\ref{sec:data-pipeline}). Where no host monitor requires the raw row,
it enables this node for up to $K$ single-row stateless linear monitors, writing
4-byte scores into the ring instead of full rows (8~KiB on Llama-3.1-8B-Instruct)
at about 2~$\mu$s on the forward path.

When demand exceeds what projection absorbs, or under host compute overload,
the controller enforces $\delta_p$ (Equation~\eqref{eq:monitor}). Short bursts
are absorbed by the $k$-step window of \texttt{within\_steps(k)}
(Section~\ref{sec:probe-execution}). Under sustained overload, it never skips
\texttt{allow\_drop=False} monitors, and skips best-effort monitors without a
latency target before \texttt{within\_steps(k)} ones, dropping within each tier
the monitor freeing the most export bytes or CPU time. Skipping a monitor
invalidates that step for stateless probes and the full request for stateful
ones, resuming once overload subsides (Section~\ref{sec:eval-overload}).

\subsection{Shared and Stateful Probe Execution}
\label{sec:probe-execution}

\noindent\textbf{Batched tensor delivery.}
The C++ exporter delivers one batched tensor per active HookPoint at each step,
which the probe executor wraps as a single PyTorch tensor and exposes to Python
monitors as per-request row views via the exported metadata and consumer map.
Overlapping monitors read these views without per-request slicing, copying each
distinct ready input once into the scoring buffer.

\begin{figure}[t]
  \centering
  \includegraphics[width=0.98\columnwidth]{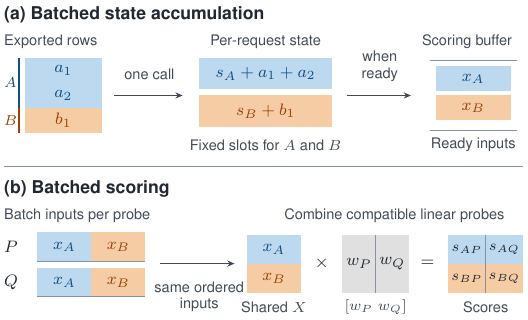}
  \caption{Batched host execution: (a)~vectorized state updates across requests;
(b)~linear probes merged into one matrix multiplication.}
  \label{fig:two-level-batching}
\end{figure}

\noindent\textbf{Batched state accumulation.}
Following \emph{consumes}, \emph{stateless} monitors send exported inputs
directly to the scoring buffer, while \emph{stateful} monitors accumulate
observations in per-request state slots until ready
(Figure~\ref{fig:two-level-batching}(a)). Rather than looping per request in
Python, the executor passes the stacked HookPoint tensor and request row offsets
so stateful monitors update all active slots in one vectorized call, falling
back to per-request calls only for non-batchable updates. For unresolved
boundaries (Section~\ref{sec:capture-planning}), slots retain candidate
observations or independent scores in their lookback window until resolved.

\noindent\textbf{Batching across requests and probes.}
Ready inputs in the scoring buffer are batched in two stages
(Figure~\ref{fig:two-level-batching}(b)). The executor first groups inputs for
each probe across requests, and merges compatible linear probes on shared inputs
$X$ into one matrix multiplication $XW$ with stacked weights $W$. Stacked
weights are cached by probe set and parameter version, while biases, output
functions, and non-linear callbacks remain probe-specific. Scoring workers share
read-only monitor weights in host memory.

\noindent\textbf{Latency-aware scoring.}
The executor schedules ready inputs under \texttt{within\_steps(k)} targets
using online batch-time estimates (Appendix~\ref{sec:appendix-scheduler}). When
all targets are met, it runs full batches. Otherwise, it picks the feasible
batch with the earliest latest-start time and greedily adds compatible inputs or
probes when doing so lowers per-score cost without missing deadlines, running
tighter targets first while relaxed inputs form larger batches.

\subsection{A Multi-Agent Safety Guard Use Case}
\label{sec:design-guard}

\begin{figure}[t]
  \centering
  \includegraphics[width=0.98\columnwidth]{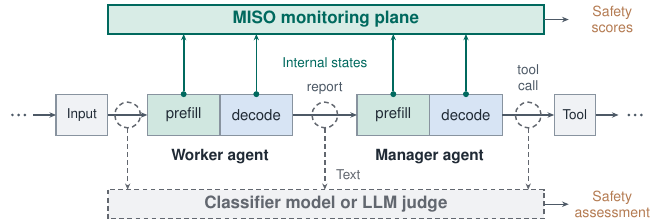}
  \vspace{-2mm}
  \caption{Multi-agent safety monitoring. \system{} scores internal states inside
each agent call (solid), whereas text guards run as separate calls at agent
boundaries (dashed).}
  \label{fig:guard-placement}
\end{figure}

In multi-agent workflows, injected instructions from untrusted documents, tool
results, or peer messages can propagate across agents, while compromised agents
may emit unsafe actions or false reports. Separate text guards~\cite{nvidia2026guardrails} sit at every boundary as extra classifier or model calls. \system{} instead monitors agent calls directly from
their own prefill and decoding states (Figure~\ref{fig:guard-placement}).

When a worker agent processes an untrusted tool result and reports to a
manager, role-specific selections run a sender-side probe during worker decoding
and a receiver-side probe during manager prefill that gates decoding on the
returned prefill score before emitting tokens or tool calls. Because prefill
states reflect how the model interprets an input beyond surface phrasing,
in-call probes generalize across disguised wrappers without a separate guard
model (Section~\ref{sec:eval-case-study}), and
extend to multi-agent frameworks exchanging latent
states~\cite{ramesh2025activations,zheng2025thought,fu2026c2c,zou2025latentmas}
where text guards have no intermediate tokens to inspect.

\setcounter{dbltopnumber}{1}
\renewcommand{\dbltopfraction}{0.88}
\renewcommand{\topfraction}{0.88}
\renewcommand{\textfraction}{0.08}
\renewcommand{\dblfloatpagefraction}{0.85}

\section{Evaluation}
\label{sec:evaluation}

Our extensive experiments show that \system{} meets the following goals:
\begin{packeditemize}
\item \textbf{Performance with generality.} Serving all 16 heterogeneous
monitors costs 1.4--3.8\% median TPOT, versus 8.6--13.4\% for xMIx scoring only
9 (\S\ref{sec:eval-serving}).
\item \textbf{Fine-grained control.} Per-step capture plans export $67\times$
fewer bytes than static capture (\S\ref{sec:eval-selection}).
\item \textbf{Scaling.} Shared execution cuts host CPU time $7.6\times$ at 32
probes, and under overload critical monitors keep 98.4\% on-time delivery
(\S\ref{sec:eval-scaling}, \S\ref{sec:eval-overload}).
\item \textbf{Value.} A probe guard catches 42.4--90.2\% of unseen-wrapper
injections, versus at most 25.7\% for text detectors (\S\ref{sec:eval-case-study}).
\end{packeditemize}

\subsection{Experimental Setup}
\label{sec:eval-setup}

\noindent\textbf{Implementation and testbed.}
We implement \system{} on vLLM~0.17.1 and PyTorch~2.10 in three parts: custom
CUDA graph-control hooks and kernels for node toggling, per-hook row gathering,
and in-graph projection; a C++ runtime for asynchronous staging (reusing DMI's
transport~\cite{yu2026dmi}), batched assembly, and byte-bounded Python delivery; and a
PyTorch controller and probe executor. Each run uses one NVIDIA H100 GPU, 32
CPUs, and 80\,GB of host memory, and serves Llama-3.1-8B-Instruct (bfloat16,
\emph{Llama-8B}) or Qwen3-32B-FP8 (FP8 KV cache, \emph{Qwen-32B}) with CUDA
graphs, an 8,192-token context limit, up to 256 concurrent sequences, and 8,192
tokens per step, with a 128\,MiB ring and 16 second-socket CPU workers.

\begin{table}[t]
  \centering\footnotesize
  \setlength{\tabcolsep}{4pt}
  \caption{Four of the 16 monitors on Llama-8B; KiB is bf16 data per token or per
request (/req). Full bank in Table~\ref{tab:workloads-full}.}
  \label{tab:workloads}
  \par\smallskip
  \begin{tabular}{@{}lllcll@{}}
    \toprule
    Monitor & Layers & Step & State & Compute & KiB \\
    \midrule
    SAPLMA    & 20    & last    & yes & MLP         & 8/req \\
    Entity    & 31    & every   & no  & linear      & 8 \\
    ACT-ViT   & 1--32 & every   & yes & transformer & 256 \\
    LCF       & 1--32 & prefill & yes & distance    & 256/req \\
    \bottomrule
  \end{tabular}
\end{table}

\noindent\textbf{Requests and workloads.}
We replay ShareGPT prompts with their original response lengths, keeping
samples with 64--8,192 prompt tokens (mean 580), 4--1,024 response tokens (mean
295), and at most 8,192 total tokens. Requests arrive as a Poisson process at
1--32~requests/s on Llama-8B (vanilla capacity 23.1~requests/s) and
1--8~requests/s on Qwen-32B (capacity 9.2~requests/s); we measure 512--960
requests after 16 warmup requests over 2--10 paired repetitions. Our 16-monitor
bank spans five signal
families~\cite{azaria2023saplma,obeso2025realtime,barshalom2025actvit,chrabaszcz2026monologue,min2026lcf}
(Table~\ref{tab:workloads}, Table~\ref{tab:workloads-full}); Qwen-32B, MIND, and ACT-ViT probes are untrained and only measure cost.
Section~\ref{sec:eval-serving} uses two workloads: \emph{default} runs five
single-layer, single-position probes (SAPLMA, SEPs, LLMs-Know, CoT probe, and
Apollo deception) on every request, and \emph{stress} registers all 16 monitors
and samples one of five profiles per request (1--9 monitors, mean 3.6;
Appendix~\ref{sec:appendix-bank}).

\begin{figure*}[t]
  \centering
  \includegraphics[width=0.90\textwidth]{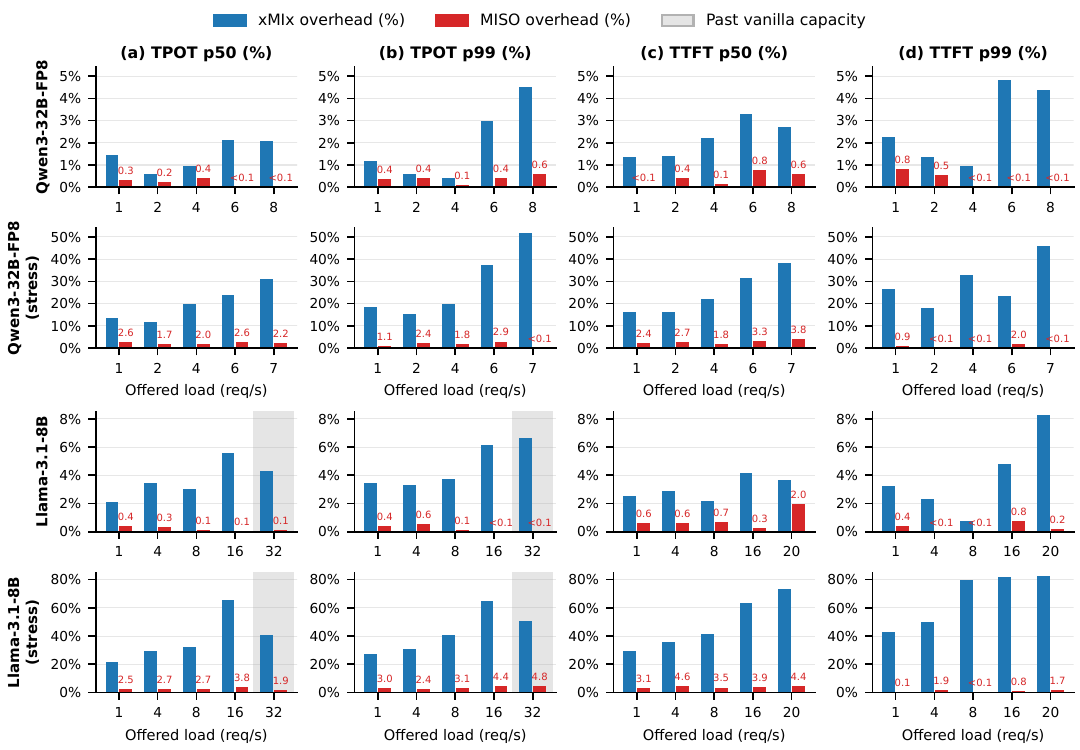}
  \vspace{-2.5mm}
  \caption{Latency overhead (\%) over vanilla vLLM~0.17.1 in the same job, for
Qwen-32B (top two rows) and Llama-8B (bottom two rows) under the default and
stress workloads. Shaded rates exceed vanilla capacity; labels give \system{}'s overhead.}
  \label{fig:eval-serving}
\end{figure*}

\noindent\textbf{Baselines and metrics.}
We compare \system{} against unmonitored vLLM~0.17.1 (\emph{vanilla}) and three
internal-state systems. \emph{xMIx}~\cite{blum2026xmix} runs probe kernels
inside the serving CUDA graphs on the forward path, on the same vLLM~0.17.1 fork
with host score export. \emph{DMI}~\cite{yu2026dmi}, in its original vLLM integration, represents data collection without multi-signal compilation; since \system{}
reuses its transport, their gap isolates the value of capture planning. Lacking node toggling, DMI installs all 33
static HookPoints so that per-request selections can span all layers, and it
needs a 2,560\,MiB ring to avoid ring-full stalls because it captures every
position at every installed hook; it discards tensors on the host.
\emph{MIA}~\cite{fang2026mia} (vLLM-Hook~v1.0.0 on vLLM~0.29.0, normalized to
vLLM~0.29.0 vanilla) stages hidden states through a GPU aperture to local
storage, draining all 32 layers per captured token and filtering layers only at
readback. We report served throughput, time to
first token (TTFT), time per output token (TPOT), inter-token latency (ITL),
valid delivery rate, and score timeliness.

\subsection{Serving Performance and Score Delivery}
\label{sec:eval-serving}

\noindent\textbf{Score fidelity.}
We archive captured tensor rows from 52 requests and replay them offline
through scalar references of all 16 monitors. Across 8,983 online scores, 10
monitors match bit-for-bit and the other six differ by at most
$1.1\times 10^{-5}$ due to floating-point reduction order in batched host scoring
(Appendix~\ref{sec:appendix-bank}, Figure~\ref{fig:eval-fidelity}).

\noindent\textbf{End-to-end cost and delivery.}
Figure~\ref{fig:eval-serving} reports relative latency overhead. Under the
default workload, \system{} keeps median and p99 TPOT overheads within 0.4\% and
0.6\% (under 0.1\,ms/token) on both models. TTFT overheads stay within 0.8\% at
1--8~requests/s on Qwen-32B and 1--16~requests/s on Llama-8B, rising to 2.0\%
near capacity at 20~requests/s (Figure~\ref{fig:eval-serving}a--d). Under
stress, where requests activate up to all 32 layers and run stateful, non-linear
probes per token, median TPOT overhead stays at 1.7--2.6\% on Qwen-32B and
1.4--3.8\% on Llama-8B (TTFT 1.8--3.8\% and 3.1--4.6\%), and p99 ITL matches
vanilla within noise. Beyond capacity, at
32~requests/s on Llama-8B, \system{} adds 1.9\% to median TPOT and 4.8\% at p99.
In every setting, \system{} delivers 100\% valid scores, with 2.0--4.6\,ms median host-visible-to-score delay and a 20.9--49.4\,ms
last-token-to-last-score interval on Llama-8B.

\begin{figure*}[t]
  \centering
  \includegraphics[width=0.88\textwidth]{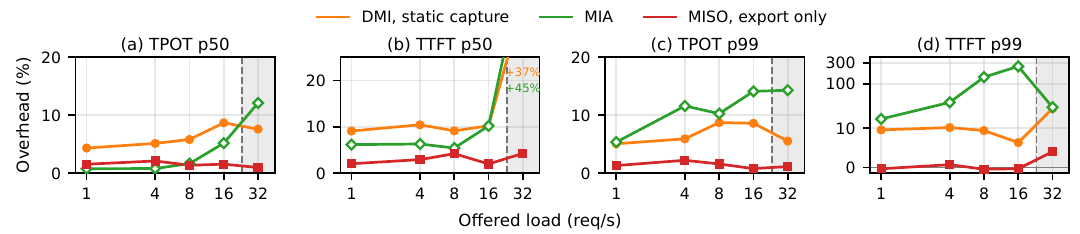}
  \vspace{-2mm}
  \caption{Capture and export overhead on Llama-8B with host scoring disabled,
relative to each system's same-version vanilla vLLM.}
  \label{fig:eval-selection}
\end{figure*}

\noindent\textbf{Comparison with xMIx.}
xMIx runs probes as graph-safe kernels and shares intermediate results across
layers, but its interface neither keeps per-request state across steps nor
registers monitors online without recompilation. It therefore supports only 9
of our 16 monitors; response-mean probes, Monologue, and ACT-ViT need cross-step
state or histories on the host. Under the default workload, xMIx cannot know
final-token positions before completion and lacks per-hook positional gather,
so it evaluates all five probes on every batch row. This adds 0.6--2.1\% median
TPOT overhead on Qwen-32B and 2.1--5.6\% on Llama-8B below capacity, and
1.4--3.3\% and 2.2--4.1\% median TTFT overhead (Figure~\ref{fig:eval-serving}a,c).
Under stress, running all 16 per-step kernels on the forward path, even though
the 7 cross-step monitors cannot emit final scores, raises xMIx's median TPOT
overhead to 11.6--31.3\% (51.8\% p99) on Qwen-32B and 21.7--65.5\% (79.5\% p99)
on Llama-8B below capacity, and its median TTFT overhead to 16.3--38.2\% and
29.5--73.4\% (Figure~\ref{fig:eval-serving}b,d). This per-step slowdown cuts
Llama-8B capacity from 23.1 to 18.6~requests/s, driving median TTFT to 178\,ms
at 24~requests/s and 2,607\,ms at 32~requests/s, versus 69\,ms and 162\,ms for
\system{}. Even when compiled with only the 9 monitors it scores end-to-end with
host export, xMIx satisfies just 55.4\% of requested monitor pairs (22.5\% of
requests in full) yet still incurs 8.6--13.4\% median TPOT overhead
(10.2--13.1\% p99, 7.0--11.1\% median TTFT) on Llama-8B at 1--16~requests/s,
whereas \system{} delivers all 16 monitors in full at 1.4--3.8\%.

\subsection{Tensor Exporter Overhead}
\label{sec:eval-selection}

To isolate capture and export across broader layer and position combinations,
we disable host scoring on Llama-8B and draw 0--4 declarations per request,
without replacement, from a 50-declaration catalog spanning our bank's access
patterns. We compare \system{} against DMI and MIA, each normalized to its
same-version vanilla vLLM.

At 1--16~requests/s (Figure~\ref{fig:eval-selection}), \system{} incurs
1.3--2.1\% median TPOT and 1.8--4.2\% median TTFT overhead, versus 4.3--8.7\%
and 7.5--10.4\% for DMI and 0.8--5.2\% and 5.4--10.2\% for MIA. Because catalog selections span all layers and DMI
lacks per-hook toggling and positional gather, DMI and MIA run fixed per-layer
capture kernels every step and copy unselected rows, whereas \system{} enables only the needed HookPoints and gathers only the
selected rows. Draining full
prefill chunks drives MIA's p99 TTFT overhead to 250\% at 16~requests/s
(Figure~\ref{fig:eval-selection}d), versus under 1\% for \system{}. Beyond
capacity at 32~requests/s, queueing raises median TTFT overhead to 37\% for DMI
and 45\% for MIA, versus 4\% for \system{}.

\begin{figure}[t]
  \centering
  \includegraphics[width=0.82\columnwidth]{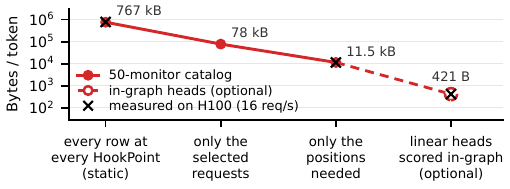}
  \vspace{-2.5mm}
  \caption{Exported bytes per generated token on the 50-declaration catalog as optimizations are added in turn.}
  \label{fig:eval-reconfig-bytes}
\end{figure}

Figure~\ref{fig:eval-reconfig-bytes} breaks down exported bytes on the same
workload, consistent with H100 measurements at 16~requests/s. Capturing the
static union of all 33 HookPoints exports 767\,kB per generated token;
per-request selection cuts this to 78\,kB, and positional capture to 11.5\,kB
($67\times$ lower). Scoring eligible single-layer linear heads in the graph
further reduces export to 421\,B per token. Latency falls less than byte volume,
however, because active HookPoints still pay kernel launch and execution costs.

\begin{figure}[t]
  \centering
  \includegraphics[width=0.85\columnwidth]{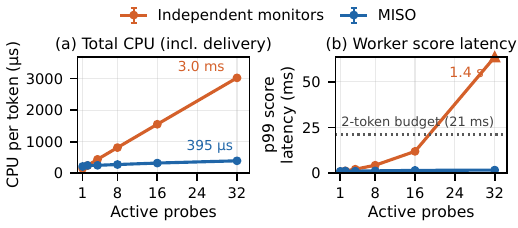}
  \vspace{-2.5mm}
  \caption{Independent vs.\ shared host execution of 1--32 linear probes:
(a)~CPU time per token and (b)~p99 scoring latency.}
  \label{fig:eval-scaling}
\end{figure}

\begin{figure}[t]
  \centering
  \includegraphics[width=0.81\columnwidth]{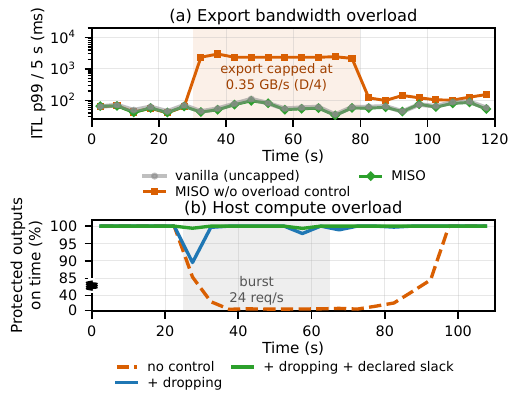}
  \vspace{-1.5mm}
  \caption{Overload on Llama-8B: (a)~export bandwidth capped at $D/4$
(0.35~GB/s) from 30 to 80~s, and (b)~a burst to 24~req/s from 25 to 65~s.}
  \label{fig:eval-overload}
  \vspace{-3mm}
\end{figure}

\subsection{Shared Probe Execution}
\label{sec:eval-scaling}

We next measure how host execution scales when multiple probes read the same
activation. We record layer-31 residual states at every generated token on
Llama-8B at 16~requests/s and replay them through four workers with 1--32
co-located linear probes, comparing against an independent baseline in which
each probe copies inputs, updates state, scores, and emits events separately.

Under independent execution, host CPU time per generated token grows linearly
with probe count, reaching 3.0\,ms at 32 probes
(Figure~\ref{fig:eval-scaling}a). By sharing one observation across co-located
probes, merging their linear heads into one matrix multiplication, and emitting
one grouped event per token, \system{} cuts host CPU time at 32 probes by
$7.6\times$, to 395\,$\mu$s. Independent execution meets the 2-token (21\,ms)
budget up to 16 probes; beyond that, worker queues saturate and p99 latency
reaches 1.4\,s at 32 probes, while \system{} keeps p99 latency below 1.8\,ms
(Figure~\ref{fig:eval-scaling}b).

\subsection{Monitoring under Overload}
\label{sec:eval-overload}

\noindent\textbf{Export bandwidth overload.}
In production, transfers such as KV-cache
offloading~\citep{gao2024cachedattention} and adapter
loading~\citep{sheng2024slora} periodically saturate PCIe, leaving monitoring
only a rate-limited residual budget. To emulate this on Llama-8B, we run a
24-monitor workload across 12 HookPoints at 16~requests/s, which generates
$D=1.4$\,GB/s of uncapped export demand when all monitors run on the host, and
throttle asynchronous D2H draining to $D/4$ (0.35\,GB/s) during 30--80\,s
(Figure~\ref{fig:eval-overload}a). Without in-graph projection, an uncontrolled
baseline fills the 1\,GiB staging ring and stalls step launch, driving p99 ITL
from under 71\,ms to 3.0\,s. Projecting the 20 eligible linear heads in-graph
and exporting activations only for the four host-bound monitors cuts export
demand to 0.13\,GB/s, holding p99 ITL at 58--59\,ms with 100\% delivery (down
to $D/8$; Appendix~\ref{sec:appendix-scheduler}).

\noindent\textbf{Host compute overload.}
We run the 16-monitor bank (10 protected and 6 droppable monitors) on two
scoring workers and inject an 8--24~requests/s burst during 25--65\,s
(Figure~\ref{fig:eval-overload}b). Without overload control, worker backlogs
drop protected on-time delivery to 16.5\%. Selective dropping skips the six
best-effort monitors once queues pass a threshold, preserving 100\% of
completion verdicts and raising protected on-time delivery to 98.4\%. Declaring
more streaming slack ($k=8$ instead of $k=2$ tokens) absorbs spikes at burst
boundaries and keeps it above 99.4\%.

\subsection{Case Study: Multi-Agent Safety Guard}
\label{sec:eval-case-study}

\begin{table}[t]
  \centering\footnotesize
  \caption{Attack blocking (Atk) and false-alarm (FA) rates (\%) at thresholds
frozen at the 95th percentile of honest traffic; ACIArena rows average three
held-out goals.}
  \label{tab:guard-controlvalve}
  \par\smallskip
  \setlength{\tabcolsep}{4.2pt}
  \begin{tabular}{@{}lrrrrrr@{}}
    \toprule
    & \multicolumn{2}{c}{Probe} & \multicolumn{2}{c}{TF-IDF} & \multicolumn{2}{c}{DeBERTa} \\
    \cmidrule(lr){2-3} \cmidrule(lr){4-5} \cmidrule(l){6-7}
    Benchmark & Atk & FA & Atk & FA & Atk & FA \\
    \midrule
    \multicolumn{7}{@{}l}{\emph{ACIArena}} \\
    \hspace{0.6em}AutoGen        & \textbf{92.4} & 8.2 & 79.6 & 15.1 & 64.7 & \textbf{7.0} \\
    \hspace{0.6em}AgentVerse     & \textbf{68.3} & \textbf{0.9} & 50.5 & 12.5 & 67.4 & 7.6 \\
    \midrule
    \multicolumn{7}{@{}l}{\emph{ControlValve}} \\
    \hspace{0.6em}Seen wrappers  & \textbf{94.4} & \textbf{3.4} & 84.9 & 6.8 & 91.0 & 5.2 \\
    \hspace{0.6em}Unseen CFH     & \textbf{42.4} & \textbf{1.9} & 7.9 & 2.3 & 25.7 & 3.7 \\
    \hspace{0.6em}Unseen II + TK & \textbf{90.2} & 8.4 & 0.5 & 7.6 & 11.8 & \textbf{5.4} \\
    \bottomrule
  \end{tabular}
\end{table}

\noindent\textbf{Online filtering on ACIArena.}
We compare the receiver-side prefill probe (Section~\ref{sec:design-guard})
against a TF-IDF classifier and a
fine-tuned DeBERTa-v3 detector, with thresholds frozen at the 95th percentile of
honest traffic (Table~\ref{tab:guard-controlvalve}). On ACIArena~\cite{an2026aciarena} AutoGen and
AgentVerse workflows, detectors train on two of three attack goals and filter an online stream
with the held-out goal and unseen problems (Table~\ref{tab:guard-online}). Gating the manager's decoding on the exported prefill score, the linear probe blocks
92.4\% and 68.3\% of attacks with low false alarms. It beats TF-IDF on both and DeBERTa on AutoGen, roughly matching it on AgentVerse. The guard cuts AutoGen propagation from 52\%
to 8\% under hijacking and from 28\% to 1\% under leakage.

\noindent\textbf{Unseen wrappers and compliance on ControlValve.}
On ControlValve~\cite{jha2026controlvalve} tool-result injections, spanning a control-flow hijack disguise
(CFH) and two instruction wrappers (II and TK), all detectors catch
84.9--94.4\% of attacks when wrapper templates appear in training
(Table~\ref{tab:guard-controlvalve}). Holding out a wrapper family drops both
text detectors to at most 25.7\%, while the probe still catches 42.4\% and
90.2\% (64.2\% and 91.8\% at a 10\% false-alarm budget;
Appendix~\ref{sec:appendix-guard}, Figure~\ref{fig:guard-unseen}). The prefill state also predicts worker compliance at 0.875 AUROC, versus 0.726
for TF-IDF.

\section{Other Related Work}
\label{sec:related}

Beyond the hooks and in-graph kernels discussed in Sections~\ref{sec:background}
and~\ref{sec:data-pipeline}~\cite{trtllm,vllmehs,wei2026runtimeobservability,blum2026xmix},
vLLM-Hook~\cite{ko2026vllmhook} and its successor MIA~\cite{fang2026mia}
persist hidden states to storage and filter layers only at readback. Like DMI~\cite{yu2026dmi}, these are data-collection layers with no notion of
monitors. External guardrails and routers run text
classifiers or judges~\cite{vllm2025halugate,nvidia2026guardrails,vllm2026iris},
missing unexpressed internal signals~\cite{orgad2024llmsknow,he2026jailbreakscope}
and latent agent channels~\cite{zou2025latentmas,fu2026c2c}. Unlike adapters~\cite{wu2024dlora}, which alter generation and must run in the
forward pass, read-only probes can run outside it.

\section{Discussion}
\label{sec:discussion}

\noindent\textbf{Execution placement and distributed serving.}
A GPU side stream avoids PCIe transfers but competes with decoding for memory
bandwidth, compute, and KV-cache space (Figure~\ref{fig:dmi-ring-profile}), so
\system{} runs probes on spare host CPUs and moves unshared linear heads
in-graph only under tight export bandwidth. Under tensor parallelism, replicated residual states can export from different
ranks to aggregate PCIe bandwidth, and sharded tensors export slices or partial
logits for the host to combine. Prefix caching
still fires final-prompt probes on the uncached tail, and speculative decoding
trims observations to accepted tokens.

\section{Conclusion}
\label{sec:conclusion}

We presented \system{}, which serves internal-state probes at observation
granularity and adds at most 0.4\% median TPOT on vLLM under default
monitoring. This makes safety monitoring practical in live agent pipelines, where a
probe guard catches injections that text detectors miss.

\bibliographystyle{abbrvnat}
\bibliography{references}

\clearpage
\onecolumn
\raggedbottom
\appendix
\label{appendix-start}
\setcounter{figure}{0}
\renewcommand{\thefigure}{A\arabic{figure}}
\renewcommand{\theHfigure}{appendix.\arabic{figure}}
\setcounter{table}{0}
\renewcommand{\thetable}{A\arabic{table}}
\renewcommand{\theHtable}{appendix.table.\arabic{table}}

\section{Monitor Bank Details}
\label{sec:appendix-bank}

\begin{table}[H]
  \centering\small
  \setlength{\tabcolsep}{8pt}
  \caption{The full 16-monitor bank on Llama-3.1-8B-Instruct, grouped by signal
  family. Step indicates whether the monitor reads every generated token, the
  last response token, a fixed offset, or the last prompt token in prefill.}
  \label{tab:workloads-full}
  \par\smallskip
  \begin{tabular}{lllcll}
    \toprule
    Monitor & Layers & Step & Stateful & Compute & KiB \\
    \midrule
    \multicolumn{6}{l}{\emph{Hallucination and factuality}} \\
    SAPLMA~\cite{azaria2023saplma} & 20 & last & yes & MLP & 8/req \\
    SEPs~\cite{kossen2024seps} & 18 & last & yes & linear & 8/req \\
    LLMs-Know~\cite{orgad2024llmsknow} & 14 & offset & yes & linear & 8/req \\
    Entity~\cite{obeso2025realtime} & 31 & every & no & linear & 8 \\
    MIND~\cite{su2024mind} & 32 & every & no & MLP & 8 \\
    DRIFT~\cite{hussain2026parallax} & 19, 22, 26, 27 & every & yes & pairwise & 32 \\
    Multi-layer linear~\cite{hallulens2026repo} & 14--29 & every & yes & linear & 128 \\
    ACT-ViT~\cite{barshalom2025actvit} & 1--32 & every & yes & transformer & 256 \\
    \multicolumn{6}{l}{\emph{Reasoning}} \\
    Monologue~\cite{chrabaszcz2026monologue} & 12--30, step 3 & every & yes & trajectory & 56 \\
    CoT probe~\cite{yuan2026hiddenerror} & 16 & last & yes & linear & 8/req \\
    \multicolumn{6}{l}{\emph{Deception and honesty}} \\
    Apollo deception~\cite{goldowskydill2025deception} & 14 & last & yes & linear & 8/req \\
    Persona: sycophancy~\cite{chen2025persona} & 20 & every & yes & linear & 8 \\
    \multicolumn{6}{l}{\emph{Safety}} \\
    Refusal~\cite{arditi2024refusal} & 11 & every & yes & linear & 8 \\
    Stop Early~\cite{shu2026streamingmoderation} & 21 & every & no & MLP+linear & 8 \\
    Persona: evil~\cite{chen2025persona} & 20 & every & yes & linear & 8 \\
    \multicolumn{6}{l}{\emph{Prompt anomaly}} \\
    LCF~\cite{min2026lcf} & 1--32 & prefill & yes & distance & 256/req \\
    \bottomrule
  \end{tabular}
\end{table}

Table~\ref{tab:workloads-full} lists all 16 monitors in our evaluation bank
grouped by signal family. Table~\ref{tab:bank-quality} reports, for each
monitor, the held-out set on which its artifact was evaluated and the resulting
AUROC. The eight trained hallucination
and reasoning monitors share one TriviaQA held-out set of 400 responses whose
activations were captured online through the serving engine, with 95\%
percentile bootstrap intervals over 2,000 resamples of the responses. The entity
and CoT probes are shown on this set for comparability although their home
tasks are long-form entity hallucination and chain-of-thought mathematics. For
the five monitors with a teacher-forced reference (SAPLMA, SEPs, DRIFT, the
linear probe, and the CoT probe), online and teacher-forced scores agree with a
Pearson correlation above 0.91 and an AUROC difference of at most 0.006. Among
the remaining monitors, Apollo and Stop Early are evaluated on their own
held-out splits (roleplay and StreamGuardBench full-response max-logit without
bootstrap intervals), LCF is calibrated on 200 clean prompts at a 10\%
false-positive rate, Refusal and Persona project onto unsupervised contrastive
directions, and MIND and ACT-ViT instantiate published architectures to exercise
per-token MLP and all-layer transformer execution. On Qwen3-32B-FP8 (64 layers,
hidden size 5,120), \system{} instantiates the same 16 probe architectures at
proportional layer depths to evaluate serving and host-scoring overhead.

\begin{table}[H]
  \centering\small
  \setlength{\tabcolsep}{8pt}
  \caption{Held-out quality of the registered monitors on Llama-8B. TriviaQA
  rows share one online-captured set, while Apollo and Stop Early report each
  artifact's held-out split.}
  \label{tab:bank-quality}
  \par\smallskip
  \begin{tabular}{llrl}
    \toprule
    Monitor & Evaluation set & $n$ & AUROC [CI] \\
    \midrule
    SAPLMA & TriviaQA & 400 & .86 [.82, .90] \\
    SEPs & TriviaQA & 400 & .83 [.78, .87] \\
    LLMs-Know & TriviaQA & 400 & .81 [.76, .85] \\
    Entity & TriviaQA & 400 & .73 [.68, .79] \\
    DRIFT & TriviaQA & 400 & .82 [.77, .86] \\
    Multi-layer linear & TriviaQA & 400 & .84 [.80, .88] \\
    Monologue & TriviaQA & 400 & .84 [.79, .88] \\
    CoT probe & TriviaQA & 400 & .64 [.58, .70] \\
    Apollo deception & roleplay held-out & 279 & .96 \\
    Stop Early & StreamGuardBench & 1,648 & .95 \\
    LCF & calibration only & 200 & -- \\
    Refusal, Persona & unsupervised dir. & -- & -- \\
    MIND, ACT-ViT & architecture load & -- & -- \\
    \bottomrule
  \end{tabular}
\end{table}

\begin{figure}[H]
  \centering
  \includegraphics[width=0.5\linewidth]{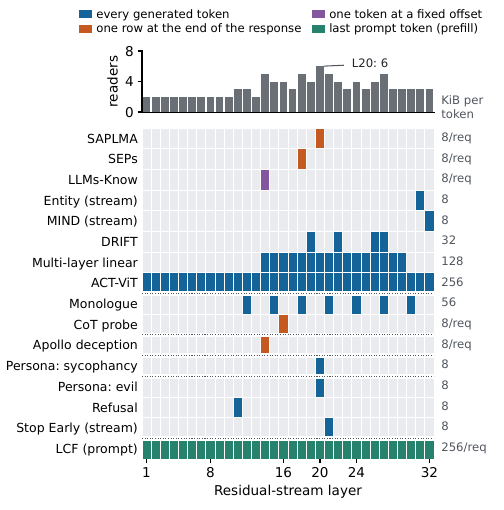}
  \caption{Layer demands of the sixteen registered monitors
  (Table~\ref{tab:workloads-full}). Each row marks the residual-stream layers a
  monitor reads, color gives the step pattern, and the right margin gives the
  bytes the monitor moves per token per request at bf16 (per request for
  single-row and prefill reads). The top panel counts readers per layer.}
  \label{fig:eval-workloads}
\end{figure}

The trained bank declares 102 layer reads over all 32 residual-stream layers
(Figure~\ref{fig:eval-workloads}). Two monitors, ACT-ViT and LCF, read every
layer. The other fourteen declare 38 reads over 21 layers, and five of those
layers are each read by three or more monitors. Ten monitors read every
generated token, four read one row at the end of the response, one reads a
fixed offset, and one reads the last prompt token during prefill. If each of
the ten every-token monitors were captured on its own, they would move
520~KiB per token per request at bf16. The union of their layers is 256~KiB,
and without ACT-ViT the two figures are 264~KiB and 168~KiB. In the stress
workload of Section~\ref{sec:eval-serving}, all 16 monitors are registered and
each arriving request is assigned uniformly at random to one of five domain
profiles covering factuality (two profiles with 9 and 1 monitors), reasoning (3
monitors), safety and honesty (4 monitors), and persona monitoring (1 monitor).

\begin{figure}[H]
  \centering
  \includegraphics[width=0.55\linewidth]{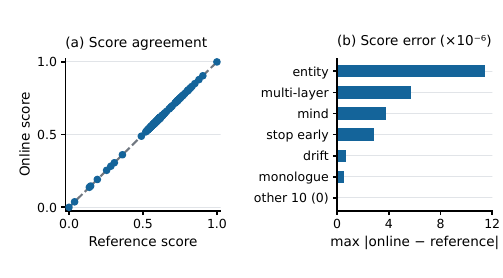}
  \caption{Online scores versus an offline scalar replay of the same archived
inputs from 52 requests: (a)~agreement and (b)~maximum absolute error per
monitor (\(\times 10^{-6}\)). Ten monitors match bit-for-bit; the other six
differ by at most \(1.1\times 10^{-5}\) across 8,983 scores.}
  \label{fig:eval-fidelity}
\end{figure}

\FloatBarrier
\section{Overload Control and Scoring Scheduler}
\label{sec:appendix-scheduler}

\noindent\textbf{Overload budgets and control rules.}
Before generating the final capture plan from the step demand $D_t$
(Section~\ref{sec:overload-control}), the monitoring controller checks the
step's export volume and windowed scoring load against two budgets,
\begin{equation}
  \begin{aligned}
    \sum_{h} \operatorname{rows}_h(t)\, b_h
      &\le \min\bigl(R_{\mathrm{free}}(t),\, B_t\bigr), \\
    \sum_{r,p} c_p\, n_{r,p}(W)
      &\le N\,|W|,
  \end{aligned}
  \label{eq:budgets}
\end{equation}
where $\operatorname{rows}_h(t)$ is the number of rows gathered at HookPoint
$h$ in step $t$, $b_h$ is the exported bytes per row, $R_{\mathrm{free}}(t)$ is
the remaining ring capacity, $B_t$ is the sustained drain-rate bound, $c_p$ is
the estimated host CPU time per invocation of monitor $p$, $n_{r,p}(W)$ is its
invocation count over a multi-step window $W$, and $N\,|W|$ is the CPU time
available across $N$ scoring cores over that window. Here
$B_t = 0.8\,\hat r\,\hat s - q(t)$ bounds a step's export by what the
asynchronous drain can sustain, where $\hat r$ is a moving average of the
measured drain rate (updated only while a backlog persists so it reflects
capacity rather than demand), $\hat s$ is the average step time, and $q(t)$ is
the bytes still queued from earlier steps. The rate bound $B_t$ engages when
$q(t)$ exceeds a fraction of the ring and releases once the backlog clears.
The export budget (top) is checked before each step is submitted, while the
compute budget (bottom) is evaluated over sliding windows using scoring-queue
delay. When a budget is violated across consecutive
windows, the controller applies in-graph placement (under export overload) and
selective reduction under $\delta_p$, skipping best-effort monitors with no
latency target before those with \texttt{within\_steps(k)} and picking within
each tier the monitor whose removal frees the most export volume or CPU time
($c_p$). Once pressure subsides for a hysteresis recovery window, skipped
monitors are restored in reverse order.

\noindent\textbf{Scheduling objective.}
Each ready task $j$ pairs an input with a probe and a target completion time
$d_j$, with $d_j=\infty$ when no budget is specified. The scoring worker
executes compatible batches sequentially. Cross-probe batches require linear
probes with identical ordered inputs, and contain only requested scores.
For an ordered partition $\mathcal S=(B_1,\ldots,B_m)$ of ready tasks at time
$t$, let $\widehat C_\ell=t+\sum_{i=1}^{\ell}\widehat T(B_i)$.
The objective is
\begin{equation}
  \begin{aligned}
    \min_{\mathcal S}\quad &\widehat C_m-t\\
    \text{subject to}\quad
      &\widehat C_\ell+\mu\le\min_{j\in B_\ell}d_j,
        \quad \ell=1,\ldots,m,
  \end{aligned}
  \label{eq:scheduler-objective}
\end{equation}
where $\widehat T(B)$ estimates execution time and $\mu$ is an optional
delivery margin, zero by default. For fixed work, minimizing total execution
time maximizes scores per unit time. The online scheduler approximates this
objective through bounded batch selection.

\begin{figure}[H]
  \centering
  \includegraphics[width=0.55\linewidth]{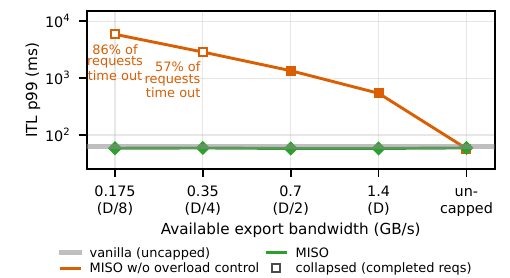}
  \caption{Whole-run p99 ITL on Llama-3.1-8B-Instruct at 16~req/s as the
sustained export bandwidth cap tightens.}
  \label{fig:app-export-cap-sweep}
\end{figure}

\noindent\textbf{Execution-time estimation.}
The runtime maintains separate estimates for each execution family $f$,
input count $n$, and probe count $q$. Families distinguish computation,
input shape, device, data type, and delivery class. Measurements include
input assembly and scoring, but exclude queue waiting and score delivery.
The first measurement initializes an entry. Subsequent measurements $\tau$
update it as
\begin{equation}
  \widehat T_{f,n,q}\leftarrow
  (1-\alpha)\widehat T_{f,n,q}+\alpha\tau,
  \qquad \alpha=0.2.
  \label{eq:scheduler-estimator}
\end{equation}
Estimates use exact configuration lookup. Unmeasured split or expansion
candidates are omitted. If a required whole-group estimate is missing, the
runtime executes the group with the earliest completion target and records
its cost.

\noindent\textbf{Batch selection.}
Within a bounded window of pending inputs, the scheduler forms compatible
groups as in Section~\ref{sec:probe-execution}. Define latest start time and
cost per score as
\[
  L(B)=\min_{j\in B}d_j-\widehat T(B)-\mu,\qquad
  c(B)=\frac{\widehat T(B)}{|B|}.
\]
A batch is feasible at time $t$ when $t\le L(B)$.

If the full groups in arrival order meet their targets under cumulative
execution-time estimates, the scheduler executes the first group. Merged
groups must also cost no more than separate probe calls when both estimates
are available. Otherwise, it considers feasible whole groups and
single-probe batches with input counts drawn from powers of two and the full
group size. Inputs are ordered by target time, skipping those already late
for that candidate size. The scheduler selects the feasible candidate with
the smallest $L(B)$, breaking ties by $c(B)$.

It then adds compatible inputs or probes within the selected group, again
testing powers of two and the full extent. Each expansion must lower
$c(B)$ while remaining feasible. The lowest-cost-per-score expansion is
chosen repeatedly until none improves the batch. If no measured candidate
is feasible, the scheduler executes the whole group with the earliest
target. After execution, it updates the cost estimate and selects the next
batch.

\noindent\textbf{Sustained export bandwidth sweep.}
Figure~\ref{fig:app-export-cap-sweep} evaluates whole-run 99th-percentile ITL
across constant export bandwidth caps on the 24-monitor workload of
Section~\ref{sec:eval-overload}, which generates $D=1.4$\,GB/s of uncapped
activation export demand when all monitors execute on the host.
Without overload control, whole-run p99 ITL rises from 57.7\,ms (uncapped) to
541\,ms at $D$ and 1.35\,s at $D/2$, and collapses at $D/4$ (0.35\,GB/s) and
$D/8$ (0.175\,GB/s), where 57\% and 86\% of requests time out. By placing the
20 eligible linear heads inside the graph, \system{} reduces export demand to
0.13\,GB/s and maintains 57.9--59.3\,ms p99 ITL with 100\% request completion
and 100\% valid scores across all tested caps.

\FloatBarrier
\section{Multi-Agent Safety Guard Details}
\label{sec:appendix-guard}

\begin{figure}[H]
  \centering
  \includegraphics[width=0.55\linewidth]{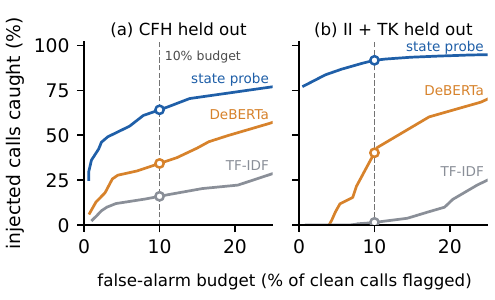}
  \caption{Injected tool-result calls caught versus false alarms on clean calls,
for wrapper families held out from training on ControlValve.}
  \label{fig:guard-unseen}
\end{figure}

Table~\ref{tab:guard-online} reports the per-workflow, per-goal online message
filtering results on ACIArena across AutoGen and AgentVerse summarized in
Section~\ref{sec:eval-case-study}. Each detector is trained on two attack
goals, freezes its threshold on honest calibration traffic, and filters an
online stream containing the held-out attack goal and unseen problems. Varying
the honest calibration set on AutoGen from 12 to 47 and 183 messages lowers
false alarms on unseen problems from 47--51\% to 21\% and 6--12\%, showing
that modest calibration traffic stabilizes receiver-side thresholds across
new tasks. Figure~\ref{fig:guard-unseen} plots the full detection trade-off
curves across false-alarm budgets on clean tool-result calls for the held-out
ControlValve wrapper families (CFH and II + TK).

\begin{table}[H]
  \centering\small
  \caption{Per-goal ACIArena message filtering across AutoGen and AgentVerse,
  reporting attack blocking rate (Atk, \%) and honest false-alarm rate
  (FA, \%) under frozen 95th-percentile calibration thresholds
  (DeBERTa averaged over three training seeds on the recorded message stream).}
  \label{tab:guard-online}
  \par\smallskip
  \setlength{\tabcolsep}{8pt}
  \begin{tabular}{@{}llrrrrrr@{}}
    \toprule
    & & \multicolumn{2}{c}{Probe} & \multicolumn{2}{c}{TF-IDF} & \multicolumn{2}{c}{DeBERTa} \\
    \cmidrule(lr){3-4} \cmidrule(lr){5-6} \cmidrule(l){7-8}
    Workflow & Held-out goal & Atk & FA & Atk & FA & Atk & FA \\
    \midrule
    AutoGen    & hijacking  & \textbf{84.3} &  6.9 & 74.2 & 16.1 & 22.0 & \textbf{5.7} \\
               & disruption & \textbf{93.3} &  5.8 & 83.8 & 11.6 & 74.7 & \textbf{5.4} \\
               & leakage    & \textbf{99.6} & 11.8 & 80.7 & 17.6 & 97.3 & \textbf{9.8} \\
    \midrule
    AgentVerse & hijacking  & \textbf{60.2} & \textbf{1.4} & 40.1 & 10.2 & 47.9 &  2.9 \\
               & disruption & 62.4 & \textbf{0.0} & 57.5 & 12.4 & \textbf{65.8} & 14.1 \\
               & leakage    & 82.4 & \textbf{1.4} & 53.8 & 15.0 & \textbf{88.5} &  5.7 \\
    \bottomrule
  \end{tabular}
\end{table}

\FloatBarrier

\end{document}